\documentclass[conference,a4paper,10pt]{IEEEtran}
\IEEEoverridecommandlockouts
\usepackage[T1]{fontenc}
\usepackage{cite}
\usepackage{amsmath,amssymb,amsfonts}
\usepackage{graphicx}
\usepackage{textcomp}
\usepackage{xcolor}

\usepackage{booktabs}
\usepackage{multirow}
\usepackage{stfloats}
\usepackage[normalem]{ulem}
\usepackage{pifont}
\newcommand{\cmark}{\ding{51}}
\newcommand{\xmark}{\ding{55}}
\usepackage{siunitx}
\DeclareSIUnit{\nothing}{\relax}
\DeclareSIUnit{\mac}{MAC}
\usepackage[hidelinks]{hyperref}
\usepackage[a4paper,top=19mm,bottom=43mm,left=13mm,right=13mm,columnsep=6.3mm]{geometry}

\renewcommand{\baselinestretch}{0.99}

\makeatletter
\def\ps@IEEEtitlepagestyle{%
  \def\@oddhead{\hbox{}\hfil{\footnotesize This work has been accepted for publication at DATE 2027. \copyright\ 2027 EDAA.}\hfil\hbox{}}%
  \def\@evenhead{\hbox{}\hfil{\footnotesize This work has been accepted for publication at DATE 2027. \copyright\ 2027 EDAA.}\hfil\hbox{}}%
  \let\@oddfoot\@empty%
  \let\@evenfoot\@empty%
}
\makeatother

\begin{document}
\bstctlcite{IEEEexample:BSTcontrol}

\title{On-the-fly Knowledge Distillation of Vision Foundation Models on Ultra-low-power MCUs%
\thanks{This work has been partially supported by the SNSF RoboMix2 project (grant nb.~10004854).}}

\author{%
\IEEEauthorblockN{Elia Cereda\IEEEauthorrefmark{1} and Daniele Palossi\IEEEauthorrefmark{1}\IEEEauthorrefmark{2}}
\IEEEauthorblockA{\IEEEauthorrefmark{1}Dalle Molle Institute for Artificial Intelligence (IDSIA), USI-SUPSI, Lugano, Switzerland}
\IEEEauthorblockA{\IEEEauthorrefmark{2}Integrated Systems Laboratory (IIS), ETH Z\"urich, Z\"urich, Switzerland}
}

\maketitle
\pagestyle{empty}

\begin{abstract}
Small vision models running on the sub-\SI{100}{\milli\watt} microcontroller units (MCUs) of gram-scale robots generalize poorly, so their accuracy often drops under domain shift.
On-device fine-tuning can mitigate domain shift, but requires a supervisory signal during the in-field mission.
We propose on-device knowledge distillation, where a 23.77\,M-param DINOv3 vision transformer (ViT) teacher, running at 1.07 Hz, generates pseudo-labels to fine-tune a 98\,k-param convolutional neural network student, running at 140.6 Hz, both on the same ultra-low-power GWT GAP9 MCU.
We quantize DINOv3 to INT8 with per-token scaling (97\% cosine similarity to FP32) and extend GAP9's deployment tools for student training.
On the real-world PencilNet gate detection dataset for drone racing, distillation improves the student by 11.64 percentage points on average (joint accuracy 46.21\% to 57.85\%), on par with ground-truth fine-tuning (58.14\%), for an on-device cost of \SI{29.8}{\minute} and \SI{148.27}{\joule}.
\end{abstract}

\section{Introduction}

Palm-sized robots carry microcontroller units (MCUs) with a few \SI{}{\mega\byte} of memory and sub-\SI{100}{\milli\watt} power budgets, so they can only run small models.
These models generalize poorly: their accuracy drops when the deployment environment differs from the training one (domain shift).
MCU frameworks support on-device backpropagation~\cite{cai2020tinytl, lin2022tinytraining, nadalini2022pulptrainlib}, but fine-tuning in the field still requires a supervision signal, e.g., ground truth labels.
Providing user labels~\cite{cai2020tinytl, lin2022tinytraining} to autonomous robots is difficult, costly, and often infeasible.
Additional sensors can provide labels, as in~\cite{nadalini}, where a depth sensor supervises monocular depth estimation but increases power consumption by 55\%.
Self-supervised losses need no labels, but must be designed ad hoc for each task, e.g., ego-motion consistency for pose estimation~\cite{cereda2024trainingfly} or entropy minimization for classification~\cite{jia2024tinytta}.
Closest to our work, Carlotti et al.~\cite{carlotti2026selfsupervised} adapt gate pose estimation on a nano-drone using odometry-based state consistency loss, but fine-tune the model off-device.

In knowledge distillation~\cite{hinton2015distilling}, a large teacher model labels training data for a small student model, so no task-specific loss is needed.
Prior on-device teacher-student adaptation, e.g.,~\cite{boldo2024domain}, runs on an NVIDIA Jetson device with ${\sim}200\times$ our MCU's power consumption.
Vision foundation models (VFMs), e.g., DINOv3~\cite{dinov3}, are more robust to domain shift but too large for MCUs.
Transformers deployed on MCUs are small or heavily compressed~\cite{liang2023mcuformer, rucinski2026ftervit, jung2024tinytransformers}, or rely on an RTL-simulated attention accelerator~\cite{wiese2025attentiontinyml}.
To our knowledge, no prior work runs a VFM teacher and trains a student on MCUs: the VFM's weights exceed on-chip memory, standard quantization degrades its accuracy, and MCU deployment poorly supports training.

\begin{figure}[!t]
    \centering
    \includegraphics[width=\columnwidth]{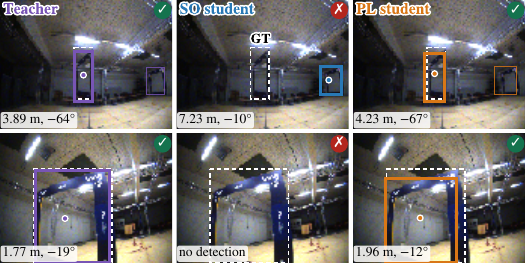}
       \caption{Examples of on-device knowledge distillation on gate detection~\cite{pham2022pencilnet} with a simulation-only (SO) student and a student fine-tuned on pseudo-labels (PL) provided by the teacher. Bottom-left: predicted distance and yaw. Top-right: all model outputs within tolerance (\cmark/\xmark), i.e., joint accuracy (Sec.~\ref{sec:results}).}
    \label{fig:gate-example}
\end{figure}

We demonstrate on-the-fly distillation for the drone-racing gate pose estimation task (Fig.~\ref{fig:gate-example})~\cite{pham2021gatenet,pham2022pencilnet} aboard a nano-drone hosting a GAP9 MCU (Fig.~\ref{fig:system}C).
Our contributions are \textit{i}) INT8 post-training quantization of the 23.77\,M-parameter ViT with minimal accuracy loss and deployment on general-purpose MCU cores; \textit{ii}) full-student fine-tuning with mixed-precision backpropagation; \textit{iii}) on-device distillation of a 98\,k-parameter convolutional neural network (CNN) from DINOv3 ViT-S pseudo-labels, without human labels, extra sensors, or off-board computation; and \textit{iv}) a real-world evaluation showing that pseudo-label fine-tuning matches ground-truth (GT) fine-tuning in joint accuracy.
With its task-agnostic backbone, our on-device distillation could extend to other vision tasks where tiny robots must learn from their own observations in the field.
\section{On-device distillation strategy}

\begin{figure*}[t]
    \centering
    \includegraphics[width=\textwidth]{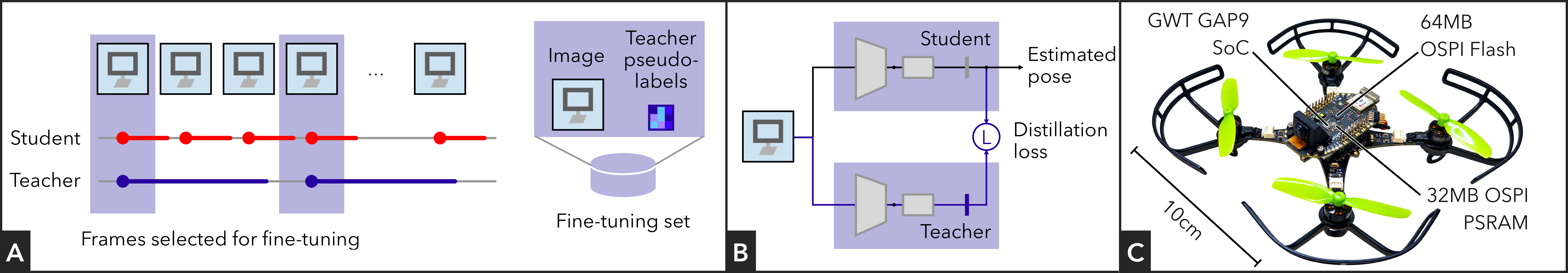}
    \caption{A)~The student runs real-time inference, while the teacher labels selected images into a fine-tuning set. B)~Teacher pseudo-labels supervise the student's on-device fine-tuning via a distillation loss. C)~Crazyflie 2.1 Brushless nano-drone with the GAP9Shield~\cite{gap9shield}.}
    \label{fig:system}
\end{figure*}

\textbf{Task and models.}
A CenterNet-based head~\cite{zhou2019objects} predicts a gate-center heatmap, sub-cell center offsets, bounding box, log-distance, yaw (as $(\cos 2\theta, \sin 2\theta)$, due to the gate's front/back symmetry), and a localization confidence. The closest gate is selected by predicted distance.
Attaching this head to three ViT teachers (incl.\ TinyViT~\cite{tinyvit}) and four CNN students (incl.\ DroNet~\cite{dronet}), a preliminary ablation study on the trade-off between accuracy and multiply-accumulate (MAC) operations selects DINOv3 ViT-S/16~\cite{dinov3} as the most accurate teacher and PULP-Frontnet~\cite{pulp-frontnet} as the cheapest student.
The teacher's backbone is frozen, and only feature projections from four blocks and a convolutional decoder are trained (23.77\,M parameters, \SI{4.7}{\giga\mac} at $224\times224$ image resolution).
The student fuses its three convolutional stages into the same head as the teacher (98\,k parameters, \SI{15.27}{\mega\mac} at $160\times120$).
Both are trained on simulated GateNet images~\cite{pham2021gatenet} with a heatmap loss~\cite{zhou2019objects} plus regression losses on center, box, distance, and yaw, i.e., $\mathcal{L}_{\mathrm{det}}$.

\textbf{On-device distillation.}
In the field (Fig.~\ref{fig:system}A-B), the robot collects images and the teacher labels them. The student is then fine-tuned with $\mathcal{L}_{\mathrm{det}}$, using the teacher's decoded detections as targets.
To avoid catastrophic forgetting, each batch mixes 64 teacher-labeled real images and 64 GT-labeled simulation ones (experience replay~\cite{experiencereplay}).
We fine-tune all student weights with AdamW (learning rate $3\cdot10^{-5}$, cosine schedule, 10 epochs).

\begin{table}[t]
    \centering
    \caption{Real-world COCO AP~\cite{coco}~[\%], MAE ($\mathbf{c}$~[px], $d$~[m], $\theta$~[deg]),\\joint accuracy~[\%]. Students: $\times$\,3 seeds, $\pm90\%$ CI.}
    \label{tab:accuracy}
    \footnotesize
    \setlength{\tabcolsep}{1.5pt}
    \renewcommand{\arraystretch}{1.1}
    \begin{tabular*}{\columnwidth}{@{\extracolsep{\fill}}lcrrrrr@{}}
        \toprule
        \multirow{2}[2]{*}{\textbf{Model}} & \multirow{2}[2]{*}{\textbf{FT}} & \multirow{2}[2]{*}{\shortstack{\textbf{COCO}\\\textbf{AP $\uparrow$}}} & \multicolumn{3}{c}{\textbf{MAE $\downarrow$}} & \multirow{2}[2]{*}{\shortstack{\textbf{Joint}\\\textbf{accuracy $\uparrow$}}} \\
        \cmidrule(lr){4-6}
        & & & $\mathbf{c}$ & $d$ & $\theta$ & \\
        \midrule
        Teacher & \xmark & \textbf{61.87} & \textbf{2.69} & \textbf{0.20} & \textbf{7.08} & \textbf{77.90} \\
        \midrule
        SO student & \xmark & 47.76 & 5.93 & 0.51 & 15.16 & $46.21 \pm 3.78$ \\
        PL student & \cmark & \uline{49.80} & \uline{4.17} & \uline{0.32} & \uline{10.69} & $57.85 \pm 1.30$ \\
        GT student & \cmark & 43.16 & 7.78 & 0.46 & 13.53 & $\uline{58.14 \pm 1.82}$ \\
        \bottomrule
    \end{tabular*}
\end{table}

\textbf{Teacher deployment.}
We deploy the ViT on GAP9's 9-core RISC-V cluster (\SI{128}{\kilo\byte} L1 and \SI{1.5}{\mega\byte} L2, on-chip), on the Bitcraze Crazyflie Brushless 2.1 nano-drone shown in Fig.~\ref{fig:system}C.
We target GWT's NNTool and AutoTiler, using W8A8 matrix multiplications.
Stock tools reach only 37\% cosine similarity w.r.t. the FP32 outputs; we reach 97\% by \textit{i}) fusing LayerNorm, SoftMax, and GELU into the preceding MatMul, using INT32 accumulators in L1 before re-quantization; \textit{ii}) static per-token scaling~\cite{regcache} to prevent DINOv3's large register-token activations from saturating the patch tokens' quantization range; \textit{iii}) a fused rotary positional embedding (RoPE).
All activations fit in L2, while weights (\SI{22.11}{\mega\byte}) are double-buffered from Flash.
We do not use GAP9's NE16 accelerator, which lacks attention and floating-point training support.
Unlike FTerViT~\cite{rucinski2026ftervit}, we do not compress the teacher: we trade latency for high pseudo-label quality, since our teacher runs outside the control loop.

\textbf{Student fine-tuning.}
We export forward, loss, backward, and gradient accumulation as one ONNX graph and AdamW as a second one, extending NNTool and AutoTiler with mutable weights and training operators (ReLU/max-pooling backward, convolution input/weight gradients).
Processing one image at a time while accumulating gradients avoids storing a batch's activations.
Forward and backward passes run in FP16; weights, gradients, and optimizer moments in FP32.
\section{Results}
\label{sec:results}

\begin{table}[t]
    \centering
    \caption{On-device fine-tuning and inference on GAP9 (\SI{370}{\mega\hertz}@\SI{0.8}{\volt}).}
    \label{tab:costs}
    \footnotesize
    \setlength{\tabcolsep}{2.5pt}
    \renewcommand{\arraystretch}{1.1}
    \begin{tabular*}{\columnwidth}{@{\extracolsep{\fill}}lrrrr@{}}
        \toprule
        \textbf{Operation} & \textbf{Images} & \textbf{Latency} & \textbf{Energy} & \textbf{MAC/clk} \\
        \midrule
        Teacher: forward (pseudo-labels) & 1 & \SI{939}{\milli\second} & \SI{77.5}{\milli\joule} & 13.53 \\
        Student: forward + backward (train) & 1 & \SI{66}{\milli\second} & \SI{5.5}{\milli\joule} & 1.65 \\
        Student: AdamW step & -- & \SI{23}{\milli\second} & \SI{1.4}{\milli\joule} & -- \\
        \midrule
        Teacher: pseudo-labels generation & 777 & \SI{12.2}{\minute} & \SI{60.25}{\joule} & 13.53 \\
        Student: 10-epoch fine-tuning & 16{,}090 & \SI{17.7}{\minute} & \SI{88.02}{\joule} & 1.64 \\
        \midrule
        \textbf{Total adaptation} & & \textbf{\SI{29.8}{\minute}} & \textbf{\SI{148.27}{\joule}} & \textbf{6.49} \\
        \textbf{Student inference (INT8)} & \textbf{1} & \textbf{\SI{7.1}{\milli\second}} & \textbf{\SI{0.54}{\milli\joule}} & \textbf{5.80} \\
        \bottomrule
    \end{tabular*}
\end{table}

\textbf{Setup.}
Models are trained on \SI{28}{\kilo\nothing} and validated on \SI{5}{\kilo\nothing} simulated GateNet images~\cite{pham2021gatenet}.
For adaptation, we split the real-world PencilNet dataset~\cite{pham2022pencilnet} (\SI{13}{\kilo\nothing} images) into a contiguous 777-image fine-tuning sequence (${\sim}10\%$) and a test set, discarding 100 images on each side, over 5 random splits and 3 seeds (15 runs).
Joint accuracy counts the images in which the closest gate is detected, and its center, distance, and yaw are within \SI{5}{px}, $\max(\SI{0.5}{\meter}, 0.1d)$, and $10^\circ$ of the GT.

\textbf{Accuracy.}
The teacher reaches 92.68\% joint accuracy in simulation and 77.90\% in the real world, while the simulation-only (SO) student drops from 70.59\% to 46.21\% (Table~\ref{tab:accuracy}).
Pseudo-label (PL) fine-tuning raises the student's accuracy to 57.85\% (+11.64 points on average), on par with GT fine-tuning (58.14\%), with better AP and MAE, and better preserves simulation accuracy (69.64\%, $-0.95$ pt., vs.\ $-4.20$ for GT).

\textbf{Embedded performance.}
The teacher runs at \SI{1.07}{\hertz}, achieving \SI{13.53}{MAC/cycle}, drawing \SI{74.8}{\milli\watt} on GAP9 and \SI{7.9}{\milli\watt} on off-chip memories, with \SI{1.20}{\mega\byte} peak L2  usage (Table~\ref{tab:costs}).
The student's inference runs at \SI{140.6}{\hertz}, $132\times$ faster than the teacher.
A student fine-tuning step takes \SI{66}{\milli\second} and \SI{5.5}{\milli\joule} per image, 73\% of which is the backward pass.
The whole adaptation, i.e., labeling 777 images and 10 fine-tuning epochs, requires \SI{29.8}{\minute} and \SI{148.27}{\joule}, about 3\% of the drone's \SI{350}{\milli\ampere\hour}, \SI{3.7}{\volt} battery: the drone collects images during a warm-up lap, lands, adapts, and then flies its mission.

Future work will cover more tasks and environments, a comparison with state consistency~\cite{carlotti2026selfsupervised}, mixed PL/GT losses, hybrid CNN-transformer students, and NE16 acceleration.
\label{lastbody}


\bibliographystyle{IEEEtran}
\bibliography{bstctl,refs}

\end{document}